%% file: main.tex
\documentclass[]{style}
\renewcommand{\leftlogofile}{fig/Tsinghua_logo.png}
\rightlogo{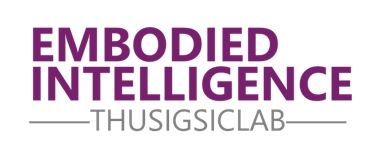}
\fancypagestyle{firststyle}{%
  \fancyhf{}%
    \fancyhead[L]{\raisebox{-11mm}[0pt][0pt]{\includegraphics[height=8.4mm]{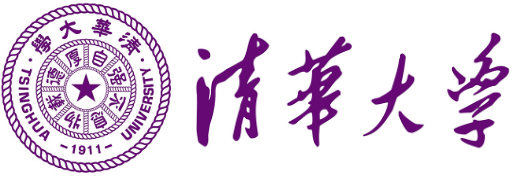}}}%
    \fancyhead[R]{\raisebox{-13mm}[0pt][0pt]{\includegraphics[height=10.4mm]{\rightlogofile}}}%
  \fancyfoot[C]{\thepage}%
}

\usepackage{lmodern}

\usepackage{amsmath,amssymb}
\usepackage{enumitem}
\usepackage{colortbl}
\usepackage{adjustbox}
\usepackage{xspace}
\usepackage{needspace}
\usepackage{wrapfig}

\usepackage{marvosym}
\usepackage{textcomp}
\usepackage{fontawesome6}

\newcommand{\method}{\textsc{Skill4Harness}\xspace}
\newcommand{\webpage}[1]{\contribution{#1}}
\titleformat*{\paragraph}{\bfseries}

\title{Emerge-Harness: Harnessing Skill-Specialized \\ VLA for Robot Use Agent System}

\author{{\bfseries 
Peixuan Song$^{*,1}$, 
Qingchi Yu$^{*,1}$, 
Yezhen Wang$^{*,1}$, 
Ruping Chen$^{1}$, \\ 
Samith Va$^{1}$, 
He Yin$^{2}$, 
Bin Qian$^{1}$, 
Fan Du$^{3}$, 
Xinrun Xu$^{1}$,
Zhe Li$^{1}$, \\
Zhirui Fang$^{4,\dagger}$, 
Ziwei Wang$^{4}$, 
Weijian Deng$^{1}$, 
Xiu Li$^{1,}$\textsuperscript{\Letter}
}}

\affiliation{{\small
$^{1}$Tsinghua University \\
$^{2}$Huazhong University of Science and Technology \quad
$^{3}$Southern University of Science and Technology \\[0.15em]
$^{4}$Nanyang Technological University

\vspace{\baselineskip}
{
$^{*}$Equal contribution
\hspace{0.9em}
$^{\dagger}$ Project leader
\hspace{0.9em}
\textsuperscript{\Letter}Corresponding author
}\\[0.55em]

}}

\webpage{%
  \centering
  {\color{blue!70!black}\faLink}\,
  \href{https://emerge-policy.github.io/EMERGE-Harness/}{\textbf{Website}}
  \hspace{6em}
  {\color{black}\faGithub}\,
  \href{https://github.com/EMERGE-Policy/EMERGE-Harness}{\textbf{Code}}
  \hspace{6em}
  {\color{orange!85!black}\faFaceSmile}\,
  \href{https://huggingface.co/THU-SIGS-EILAB/Emerge-Harness}{\textbf{Hugging Face}}
}

\firstfig[width=\linewidth][\textwidth]{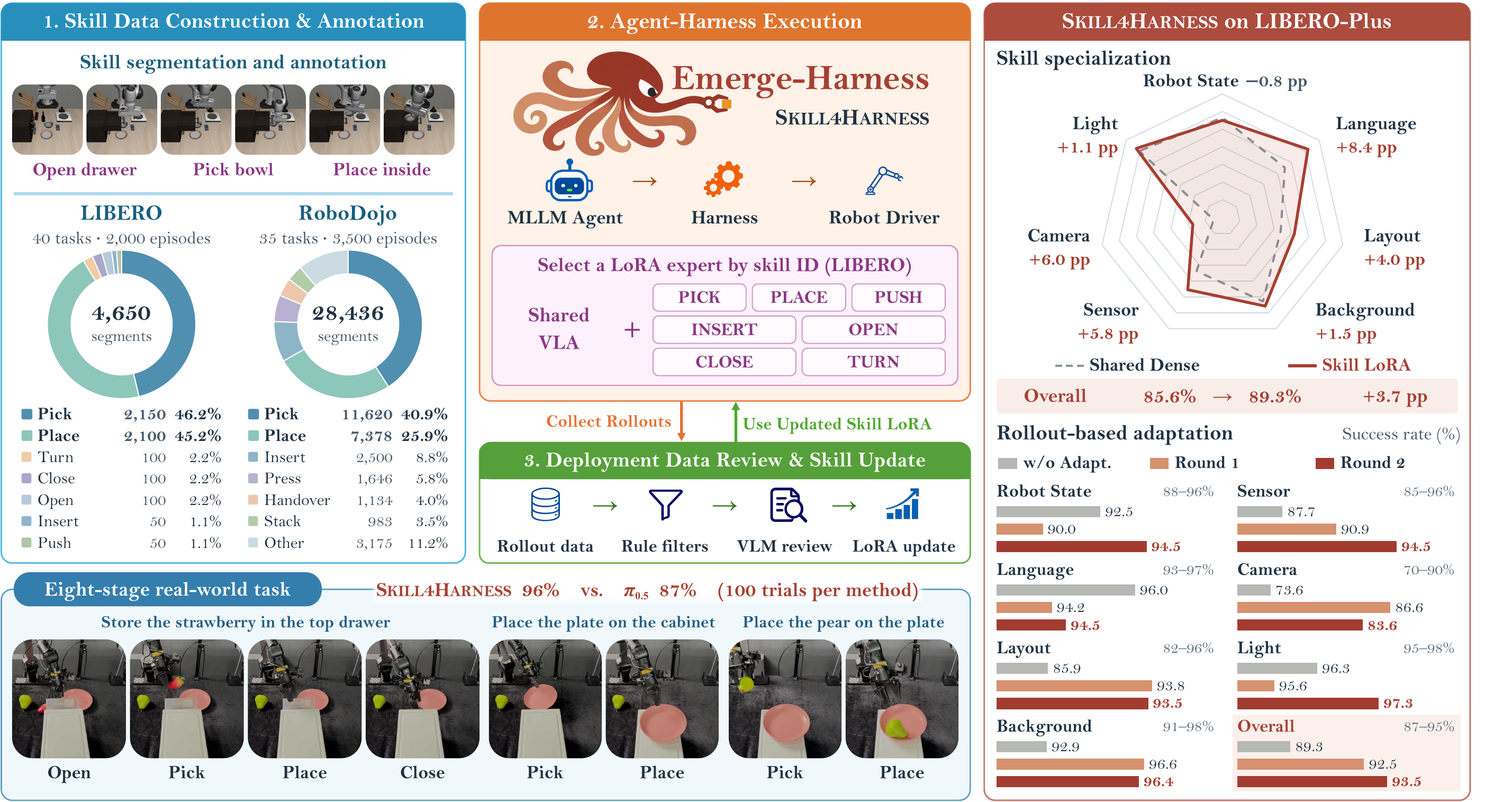}
{{\textbf{Overview of Skill4Harness and its skill-level learning loop.}} (a) LIBERO and RoboDojo task demonstrations are segmented into labeled skill trajectories to train skill-specific experts on a shared VLA backbone. (b) A task-level agent decomposes each instruction and invokes the matching expert through a skill-specific harness. (c) Rollout segments are filtered and reviewed before they update the corresponding experts; the callouts summarize LIBERO-Plus robustness and real-robot task success.}
{fig:001}

\input{section/00_abstract}

\begin{document}
\maketitle

\input{section/01_intro}
\input{section/02_data}
\input{section/03_method}
\input{section/04_improvment}

\input{section/05_experiments}
\input{section/06_related_work}
\input{section/07_conclusion}

\clearpage
\bibliographystyle{unsrtnat}
\bibliography{references}

\clearpage
\appendix
\input{section/08_experimental_details}

\end{document}

%% file: section/00_abstract.tex
\abstract{

Vision-Language-Action (VLA) models trained on task-level demonstrations must jointly capture task intentions and diverse local manipulation behaviors, making it difficult to explicitly organize, invoke, and selectively improve individual skills.We propose \textbf{\method}, a Robot Use Agent (RUA) system that organizes robot capabilities into callable, skill-specific harnesses, each backed by a dedicated VLA expert. Central to our approach is restructuring task-level demonstrations into skill segments with explicit temporal boundaries and semantic labels, which serve as the training data for the corresponding skill experts. Each harness defines a clear execution scope and maps skill-level instructions to local actions. During execution, a main agent interprets the task, decomposes it into steps, and selects and invokes the appropriate skill experts through their harnesses. To further improve individual skills, we collect skill-level trajectory segments during rollouts and combine them with existing demonstrations to update the corresponding experts. This process connects skill execution with targeted policy adaptation, allowing additional interaction data to improve performance at the skill level. Simulation and real-robot experiments evaluate the performance and robustness of \method and demonstrate the benefits of incorporating rollout-collected skill segments into subsequent training. By aligning demonstration annotation, expert training, agent invocation, and policy adaptation at the skill level, \method provides a unified framework for agent-guided skill composition and iterative improvement.
}

%% file: section/01_intro.tex
\section{Introduction}
\label{sec:introduction}

Vision-Language-Action (VLA) models combine visual perception, language understanding, and action generation for language-instructed robotic manipulation \cite{brohan2023rt2,kim2024openvla,black2024pi0}. Built on large-scale vision-language pretraining and fine-tuned on embodied demonstrations, they have shown strong performance across a range of manipulation tasks. Yet demonstrations are commonly organized around complete task instructions, with multiple manipulation phases represented under a single objective. This organization does not explicitly associate individual skills with the data used to train them, making it difficult to invoke and selectively improve those skills as distinct capabilities.

One approach to long-horizon manipulation separates high-level task planning from low-level execution: a language or vision-language model selects subtasks or generates instructions, while a controller translates them into robot actions \cite{ahn2022saycan,huang2023voxposer,huang2022innermonologue,hu2026orchestrating}. Robot-use-agent (RUA) frameworks extend this separation by exposing policies and other robot capabilities through executable harnesses, which an agent can invoke through structured interfaces \cite{fang2026emerge,chu2026openrua,chen2026showharness,li2026roboharnessk1}. Such interfaces enable an agent to compose capabilities into a task-level plan, but task decomposition alone does not produce policies specialized for the skills being invoked.

Consider an agent asked to open a drawer and place a bowl inside. It may decompose the task into \textit{open}, \textit{pick}, and \textit{place}, yet use the same task-level VLA to execute each instruction. The agent reasons in terms of individual skills, while the policy is trained on demonstrations of complete tasks. Moreover, rollout experience cannot be used to improve a particular skill unless the relevant data are associated with that skill. This mismatch motivates our question: \textit{How can an agent invoke skill-specialized VLA policies and use its execution experience to improve them selectively?}

We propose \method, a RUA system that connects skill-level data construction, policy invocation, and rollout-based adaptation. We first reorganize task demonstrations into temporally bounded skill segments, each with a skill label and a concise local instruction. Segments are grouped by skill to train separate LoRA experts on a shared VLA backbone. At execution time, an agent decomposes the task and requests a skill with a local instruction; the harness selects the corresponding expert and coordinates its execution through the robot driver. The shared skill labels connect the supervision used for training with the capabilities exposed to the agent.

\method also uses execution experience to improve individual experts. A driver-level collector records observations, actions, and invocation metadata during agent rollouts. Candidate skill segments are screened with rule-based checks and reviewed using sampled observations and execution records. Accepted segments are combined with the corresponding demonstration data to fine-tune the skill-specific LoRA experts while keeping the shared backbone fixed. This process links agent-guided execution to targeted policy adaptation.

We evaluate \method on LIBERO, LIBERO-Plus, RoboDojo, and two real-world manipulation tasks: an eight-stage long-horizon task and sequential insertion of two tubes. On LIBERO-Plus, the seven-expert configuration improves from 89.3\% success without rollout adaptation to 92.5\% and 93.5\% after the first and second adaptation rounds, respectively. In the real world, \method achieves 96\% success over 100 trials on the eight-stage task and 82\% over 50 trials on tube insertion, compared with 87\% and 76\% for the respective task-level $\pi_{0.5}$ baselines. We also evaluate the eight-stage task under lighting and object-layout changes and execution interruptions, and report skill-level agent API overhead.

Our contributions are as follows:
\begin{itemize}[leftmargin=*]
\item We construct skill-level supervision from task demonstrations by annotating temporal boundaries, skill labels, and local instructions. The resulting data train skill-specific VLA experts and support arm-specific supervision for bimanual demonstrations.
\item We develop a skill-oriented RUA interface in which an agent selects a skill and issues a local instruction, while a harness routes the request to a corresponding VLA expert for execution and records its outcome.
\item We introduce a rollout-based data collection and review pipeline that associates accepted execution segments with their corresponding skills and uses them to update the skill-specific experts. Simulation and real-world experiments evaluate task performance, adaptation, robustness, and agent API overhead.
\end{itemize}

%% file: section/02_data.tex
\section{Skill-Level Data Construction}
\label{sec:data}

As shown in Fig.~\ref{fig:001}, \method connects skill-level data construction, policy execution, and adaptation through a shared skill vocabulary $\mathcal{K}$. Each skill $k\in\mathcal{K}$ has a training dataset and a skill-specific LoRA expert. We construct these datasets from task demonstrations (Section~\ref{sec:data}), let an agent invoke the corresponding experts through a structured harness (Section~\ref{sec:RUA}), and use reviewed rollout segments to improve the same experts (Section~\ref{sec:Improvment}).

\begin{figure}[tbp]
    \centering
    \includegraphics[width=\linewidth]{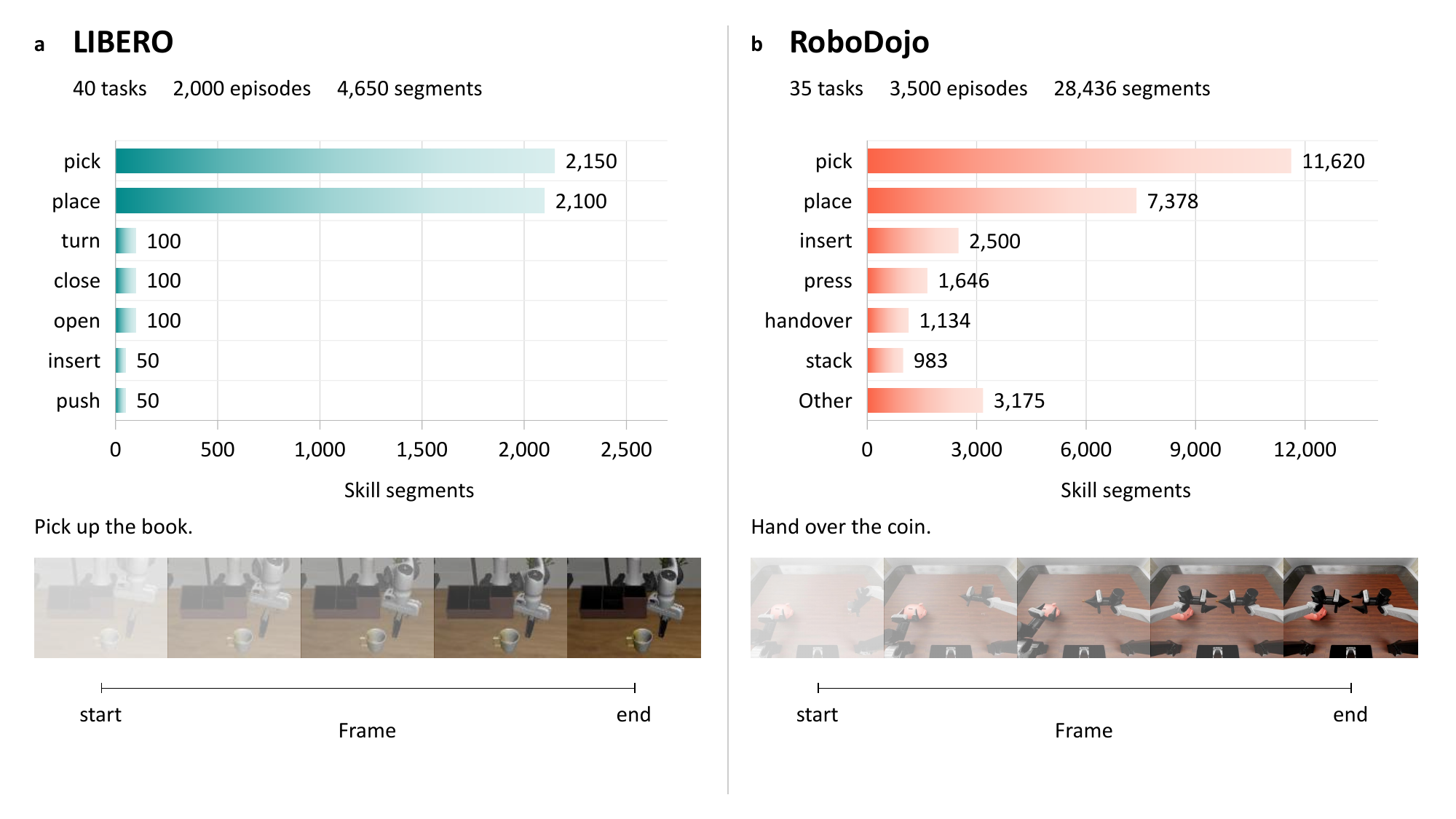}
    \vspace{-1cm}
    \caption{Skill-level data construction from LIBERO and RoboDojo demonstrations. The distributions report the number of segments per skill, while the example sequences illustrate their temporal boundaries and local instructions. These annotations turn task demonstrations into skill-specific training examples for the corresponding LoRA experts.}
    \label{fig:data_overview}
\end{figure}

A skill-specific harness requires a policy trained for the manipulation behavior that the agent invokes. Complete task demonstrations do not provide this supervision: they combine manipulation phases under one task instruction. We therefore reorganize LIBERO~\cite{liu2023libero} and RoboDojo~\cite{chen2026robodojo} demonstrations into temporally bounded skill segments, pairing each segment with a skill label and a local instruction (Fig.~\ref{fig:data_overview}). The skill label selects the expert to train, while the local instruction specifies the operation that expert should execute.

\paragraph{Skill-level representation.}

A demonstration is $\tau=\{(\mathcal{I}_t,s_t,a_t)\}_{t=1}^{T}$, where $T$ is its length, and $\mathcal{I}_t$, $s_t$, and $a_t$ are the multi-view images, robot state, and action at step $t$. Segment $i$ is annotated as $z_i=(l_i,r_i,\ell_i,k_i)$, with inclusive step interval $1\leq l_i\leq r_i\leq T$, local instruction $\ell_i$, and skill label $k_i\in\mathcal{K}$. For example, opening a drawer and placing a bowl inside yields separate \texttt{open}, \texttt{pick}, and \texttt{place} segments with their instructions.

At step $t$ in segment $i$, the policy input is $x_t^{(i)}=(\mathcal{I}_t,s_t,\ell_i)$. For each skill $k$, we pool training samples from all annotated demonstrations:
{
\[
\mathcal{D}_{k}^{(0)}=
\bigcup_{\tau}\ \bigcup_{i:k_i=k}
\left\{(x_t^{(i)},A_t^{(i)},M_i)
\mid l_i\leq t\leq r_i\right\}.
\]
}
Here $A_t^{(i)}$ is the length-$h$ action target for segment $i$, with $h$ the action-chunk horizon, and $M_i$ is its action-channel mask, defined below. Segment annotations and time indices are local to each demonstration $\tau$. The local instruction $\ell_i$ replaces the full-task instruction as the VLA's language condition; the full-task instruction remains episode metadata. The skill label selects the dataset and expert, rather than serving as an additional neural-network input.

\paragraph{Annotation and validation.}
We define skill meanings, temporal-boundary rules, and instruction formats via reference annotations and an annotation guide. Following this guide, an AI-assisted annotator uses the task instruction and recorded observations, robot states, and actions to propose skill intervals, labels, and local instructions, including the acting arm for dual-arm demonstrations. We then check annotation validity, temporal alignment, and consistency with the trajectory, flagging unlabeled intervals, conflicting overlaps, and ambiguous cases for review before selecting training data. Annotations are stored separately so they can be revised without changing the recorded trajectories. Section~\ref{sec:supp_skill_construction} provides the input preparation, boundary-selection criteria, validation, and interval-extension details.

\paragraph{Skill-specific supervision.}
To keep each action target within its segment, we define $A_t^{(i)}=(a_{\min(t+d,r_i)})_{d=0}^{h-1}$ for $l_i\leq t\leq r_i$. Thus, chunks extending beyond $r_i$ repeat the segment's final action rather than include actions from the next skill. Steps outside retained intervals provide no skill-specific supervision.

For dual-arm trajectories, segment $i$ also has an acting-arm label $u_i\in\{\mathrm{left},\mathrm{right},\mathrm{both}\}$. With left-arm channels followed by right-arm channels, its mask is
{
\[
M_i=
\begin{cases}
[\mathbf{1}_7,\mathbf{0}_7], & u_i=\mathrm{left},\\
[\mathbf{0}_7,\mathbf{1}_7], & u_i=\mathrm{right},\\
[\mathbf{1}_7,\mathbf{1}_7], & u_i=\mathrm{both}.
\end{cases}
\]
}
Here $\mathbf{1}_7$ and $\mathbf{0}_7$ are seven-dimensional vectors of ones and zeros; a one selects an action channel for supervision. For single-arm data, all valid action channels are selected. Any padded action dimensions are masked from the loss. The same mask applies to every action in the chunk, and the acting arm is included in the local instruction for dual-arm data. Overlapping segments are retained only when their masks select disjoint arm channels.

We train a skill-specific LoRA expert on each $\mathcal{D}_k^{(0)}$, using the VLA's training objective on the action channels selected by $M_i$. All experts share a fixed VLA backbone $\theta$ and have separate trainable LoRA parameters $\phi_k^{(0)}$. During execution, the same skill label $k$ selects the expert trained on that skill's demonstrations.


\subsection{Skill Construction}
\label{sec:supp_skill_construction}

\begin{figure}[tbp]
    \centering
    \includegraphics[width=\linewidth]{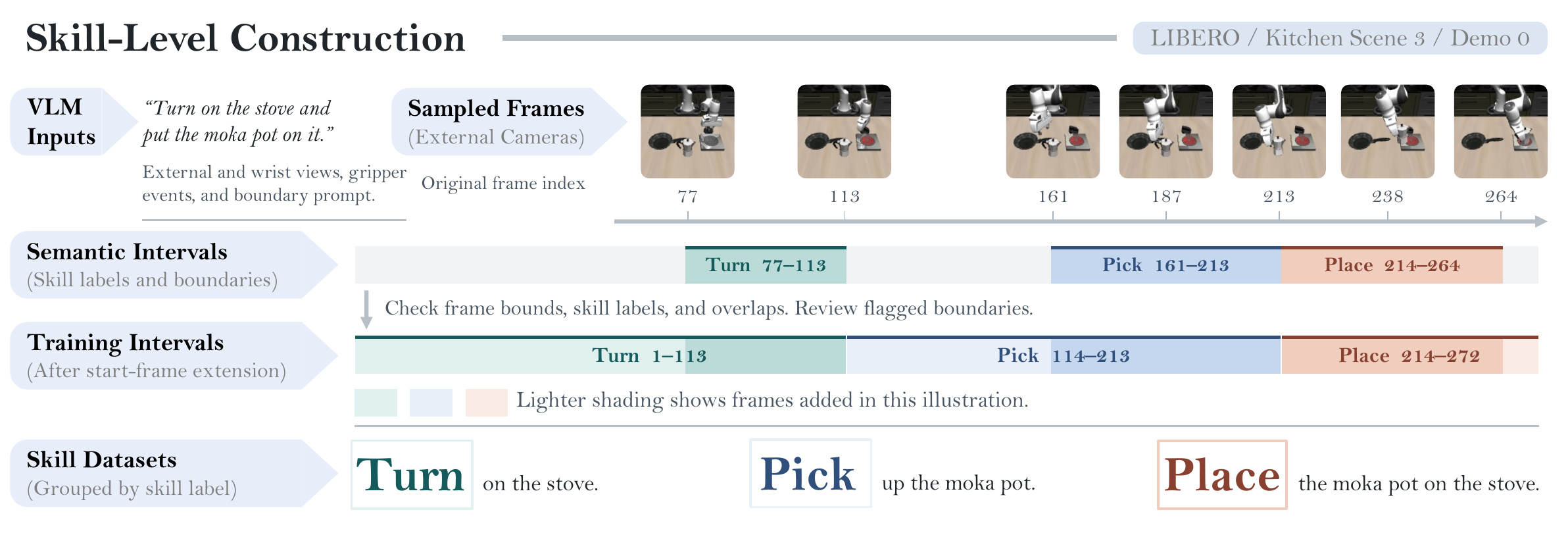}
    \caption{Skill-level data construction. A VLM segments task
    demonstrations into labeled temporal intervals using the instruction,
    multi-view observations, and gripper events. After validation, the
    intervals are extended to include preceding entry states and grouped
    by skill with local instructions. Lighter shading denotes frames added
    during interval extension.}
    \label{fig:supp_skill_construction}
\end{figure}

\paragraph{Input preparation and VLM invocation.}
Fig.~\ref{fig:supp_skill_construction} summarizes how a task demonstration
is converted into skill-specific training data. For each episode, we
prepare the visual observations, the task instruction, the source-frame
count and frame rate, and a summary of gripper signals. For LIBERO,
Qwen 3.8 Max receives a side-by-side external and wrist video, exported
at 20 FPS and sampled at 10 FPS, because it directly processes this video
representation. For RoboDojo, GPT-6.1 Sol receives a chronological image
sequence sampled at 10 FPS from the 25-FPS source, where each image
combines the overhead and two wrist views, so that it can reason over
synchronized views and dual-arm interactions. Original frame indices map
the returned intervals to the recorded observations and actions.

In LIBERO, changes in the gripper commands serve as candidate opening
and closing events, with measured gripper states as supporting evidence.
In RoboDojo, candidates are derived from the command and state signals
of each arm. Each event has a search window of 20 source frames in each
direction, clipped to the episode bounds. The request combines these
inputs with the annotation prompt and examples of reviewed annotations.

\paragraph{Prompt design and boundary selection.}
The prompt defines the skill vocabulary and the conditions that mark
each skill's semantic start and end. The VLM uses the task instruction
to identify the operation and its target, and the visual observations
to determine when it occurs. Gripper events point to candidate frames:
a closing event prompts the model to check whether the object starts
moving with the gripper, while a turning operation is identified from
the visible rotation of the target control. The rules below illustrate
the criteria used in the prompts.

\begin{enumerate}[leftmargin=*]
\item \textsc{Pick} (LIBERO).
\textbf{Start frame.} The gripper reaches its final alignment above the
target before closing.
\textbf{End frame.} The target visibly lifts and follows the closed
gripper for the first time.

\item \textsc{Place} (LIBERO).
\textbf{Start frame.} Right after the preceding pick ends.
\textbf{End frame.} The released object first comes to rest at the
location specified by the local instruction.

\item \textsc{Turn} (LIBERO).
\textbf{Start frame.} The target control first begins rotating toward
the requested configuration.
\textbf{End frame.} The control reaches the requested configuration
and comes to rest.

\item \textsc{Handover} (RoboDojo).
\textbf{Start frame.} The giving arm begins presenting the object, or
the receiving arm begins approaching it to take control. If the transfer
directly follows a pick of the same object, the interval starts right
after that pick ends.
\textbf{End frame.} The giving gripper releases and disengages, leaving
the receiving arm in stable control of the object.

\item \textsc{Insert} (RoboDojo).
\textbf{Start frame.} The object enters the final alignment or contact
phase that initiates insertion.
\textbf{End frame.} The object is seated and stable at the target.
\end{enumerate}

\paragraph{Output verification and interval extension.}
The VLM returns one JSON record per episode. Each segment contains the
fields of $z_i$ in Section~\ref{sec:data}, namely the skill label $k_i$,
the local instruction $\ell_i$, and the inclusive interval $[l_i,r_i]$,
together with the boundary evidence and a review flag
(\texttt{needs\_review}). RoboDojo segments also give the acting-arm
label $u_i$. The VLM sets the review flag when the evidence cannot
establish a segment boundary or another required detail, such as the
acting arm in RoboDojo.

We check the schema, frame bounds, segment order, and skill labels, and
verify that local instructions keep the object and target names of the
task instruction. Intervals must be disjoint in LIBERO and may overlap
in RoboDojo only for disjoint arms. These checks establish structural
consistency. Human annotators inspect the recorded camera views of
flagged cases and of a randomly sampled subset of segments, verify the
temporal boundaries, and correct annotation errors when necessary.

We then extend the preliminary intervals to include the entry states
from which the corresponding policies may be invoked during deployment.
For a sequential LIBERO demonstration $\tau$ of length $T$
($t=1,\ldots,T$), let $[\bar{l}_i,\bar{r}_i]$ be the preliminary semantic
interval of segment $i$. Its final training interval $[l_i,r_i]$ is
given by
\[
l_1=1,\qquad l_i=\bar{r}_{i-1}+1\quad\text{for }i>1,
\]
with $r_i=\bar{r}_i$, except that the last segment ends at $T$. Thus,
steps before the first interval, between two intervals, and after the
last interval are assigned to the first, the following, and the last
skill, respectively. The resulting intervals jointly cover the
trajectory and are the $[l_i,r_i]$ used to construct
$\mathcal{D}_k^{(0)}$ in Section~\ref{sec:data}.

For RoboDojo, we extend the start of each segment backward over preceding
steps with sustained motion of its acting arm or arms, stopping at the
most recent preceding segment that involves any of the same arms.
Segments of disjoint arms may therefore overlap, while steps without
such arm motion remain unlabeled. This procedure broadens the entry
states observed during training and is intended to reduce the mismatch
between training and deployment.

%% file: section/03_method.tex
\section{\method}
\label{sec:RUA}

\begin{figure}[tbp]
\centering
\includegraphics[width=\linewidth]{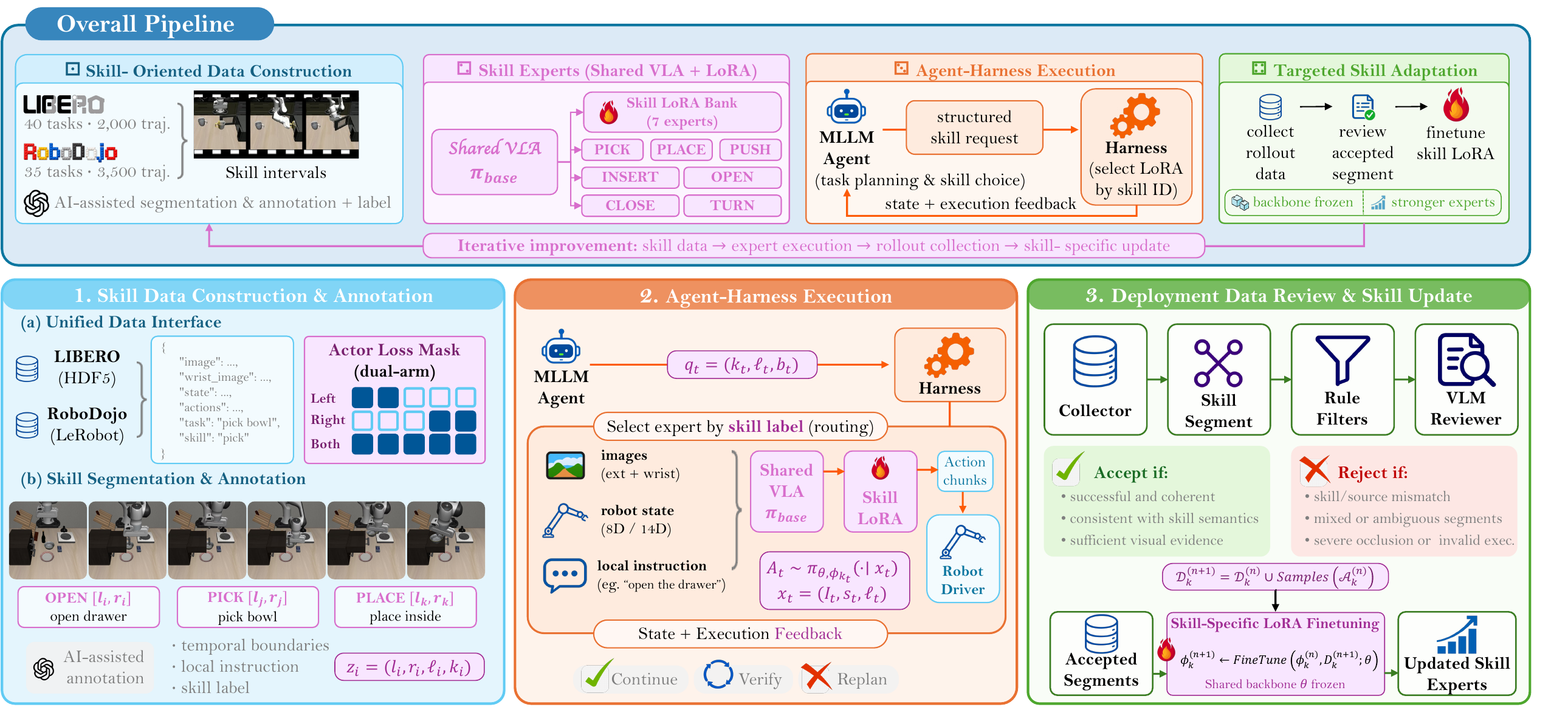}
\caption{Overview of \method. Task demonstrations are segmented into skill-level training data for LoRA experts on a shared VLA backbone. During deployment, a task-level agent invokes the experts through a structured harness. Collected rollout segments undergo rule-based filtering and VLM review before being used to update the corresponding LoRA experts, while the shared backbone remains frozen.}
\label{fig:method_overview}
\end{figure}

The LoRA experts trained in Section~\ref{sec:data} execute manipulation skills. Completing a task requires deciding which skill to use, what operation it should perform, and when to switch skills. In \method (Fig.~\ref{fig:method_overview}(2)), a task-level agent makes these decisions, while a policy harness selects the requested expert and passes its actions to the robot driver. The agent can invoke rule-based actions when appropriate.

\paragraph{Skill requests.}
Given the task instruction $g$, current observation $o_t$, and execution context $c_t$, the agent maintains a plan and selects the next unfinished manipulation phase. The observation includes the images $\mathcal{I}_t$ and robot state $s_t$; the context records completed subtasks and execution feedback from previous invocations. For an invocation beginning at step $t$, the agent issues $q_t=(k_t,\ell_t,b_t)$, where $k_t\in\mathcal{K}$ identifies the skill, $\ell_t$ describes the local operation, and $b_t$ is the maximum number of control steps for that invocation. The instruction names the target object and, when needed, its destination or desired spatial relation.

\paragraph{Skill expert execution.}
The harness checks $k_t$ against the available experts and selects the corresponding LoRA expert $\pi_{\theta,\phi_{k_t}}$, where $\phi_{k_t}$ denotes its current adapter parameters. It passes $x_t=(\mathcal{I}_t,s_t,\ell_t)$ to the expert, which predicts a length-$h$ action chunk
{
\[
\widehat{A}_t\sim\pi_{\theta,\phi_{k_t}}(\cdot\mid x_t).
\]
}
Here $\widehat{A}_t$ contains $h$ predicted actions, whereas $a_t$ denotes the action actually executed at step $t$. The driver executes actions from the chunk, updates observations, and re-queries the expert for closed-loop control within budget $b_t$. The requested skill and instruction remain fixed within an invocation. The harness handles routing and execution; the agent handles task planning. Experts can therefore be updated without changing the invocation interface.

\paragraph{Feedback and execution records.}
After each invocation, the framework checks the updated observation against the skill's completion criterion. If the operation remains incomplete but is progressing, the same expert may be invoked again with the same instruction. Completion, failure, or the need for a different skill returns control to the agent, which updates the plan, selects the next skill, or initiates recovery.

We index invocations by $j$ to distinguish them from skill segments $i$. If invocation $j$ begins at step $t_j$, its request is $q_j=q_{t_j}=(k_j,\ell_j,b_j)$. We record the selected expert, observations before and after execution $(o_j^{-},o_j^{+})$, and outcome $y_j$, which contains the executed action count and returned status. For $N$ invocations, the records are
{
\[
\mathcal{E}=\left\{\left(q_j,\pi_{\theta,\phi_{k_j}},o_j^{-},y_j,o_j^{+}\right)\right\}_{j=1}^{N}.
\]
}
These records link each request to its execution outcome. Section~\ref{sec:Improvment} combines them with recorded observations and actions to identify skill segments for adaptation.

%% file: section/04_improvment.tex
\section{Rollout-Based Skill Improvement}
\label{sec:Improvment}

Agent rollouts encounter object configurations and execution states beyond the original demonstrations. These interactions can provide additional skill-level supervision, but may contain failed attempts or unrelated actions. We therefore collect candidate segments, review their execution quality and semantic consistency, and use accepted segments to fine-tune the corresponding LoRA experts, this process is illurated as Fig.~\ref{fig:method_overview}(3). The collector records each control step, while a VLM reviewer assesses candidates outside the main control loop. We index collection and update rounds by $n=0,1,\ldots$, starting from the demonstration datasets $\mathcal{D}_k^{(0)}$ and trained adapters $\phi_k^{(0)}$.

\paragraph{Collecting candidate segments.}
The collector records multi-view images, robot states, executed actions, and execution metadata at the robot driver. It captures actions from VLA policies, VLM-generated actions, and other control operations without changing the agent's task-solving behavior. A rollout of length $T$ is $\rho=\{(\mathcal{I}_t,s_t,a_t,\ell_t,\eta_t)\}_{t=1}^{T}$, using the same image, state, and action notation as Section~\ref{sec:data}. Here $a_t$ is the action actually executed, $\ell_t$ is the current local instruction, and $\eta_t$ records the action source and invocation metadata from $\mathcal{E}$.

Using local instructions and execution records, the collector identifies skill segments with the same annotation $(l_i,r_i,\ell_i,k_i)$ as in Section~\ref{sec:data}. Boundaries follow the operation's scope, so one segment may contain actions from multiple control sources or invocations. For round $n$, the candidate set for skill $k$ is
{
\[
\mathcal{C}_{k}^{(n)}=
\left\{(\rho_{[l_i,r_i]},\ell_i)\mid k_i=k\right\}.
\]
}
Here $\rho_{[l_i,r_i]}$ restricts the source rollout to the inclusive interval $[l_i,r_i]$. Candidates are pooled across the round's rollouts, with intervals local to each source rollout. Each segment retains observation--action alignment and action-source metadata. Rule-based checks remove candidates that exceed the action-step limit, mismatch the assigned skill, span multiple skills without a clear target, or have severe occlusion across the views before VLM review.

\paragraph{Reviewing execution quality.}
The VLM reviewer examines sampled initial, intermediate, and final frames alongside the skill label, local instruction, and execution records. It checks whether the intended state change occurs and whether the intervening actions form a coherent, efficient execution. Intermediate frames help identify repeated failures or irrelevant actions that a successful final state alone would conceal. For picking, for example, the object must visibly lift; gripper closure alone is insufficient.

The reviewer accepts segments whose actions serve the requested operation and its necessary prerequisites. It rejects incomplete operations, clearly inefficient execution, unrelated manipulation, additional independent skills, or insufficient visual evidence. The accepted set is $\mathcal{A}_{k}^{(n)}=\{c\in\mathcal{C}_{k}^{(n)}\mid R_{\mathrm{VLM}}(c,k)=1\}$, where $c$ is a candidate segment with its instruction and $R_{\mathrm{VLM}}(c,k)\in\{0,1\}$ indicates rejection or acceptance. This review selects training data; it does not issue corrective commands to the agent.

\paragraph{Updating Skill experts.}
We convert accepted segments into training samples using the local instructions, chunk-boundary rules, and action-channel masks of Section~\ref{sec:data}. Denoting this conversion by $\operatorname{Samples}$, the dataset update is
{
\[
\mathcal{D}_{k}^{(n+1)}=\mathcal{D}_{k}^{(n)}
\cup\operatorname{Samples}(\mathcal{A}_{k}^{(n)}).
\]
}
We then fine-tune the corresponding adapter on the augmented dataset, starting from $\phi_k^{(n)}$ and keeping the shared backbone $\theta$ fixed:
{
\[
\phi_{k}^{(n+1)}\leftarrow
\operatorname{FineTune}\left(\phi_{k}^{(n)},\mathcal{D}_{k}^{(n+1)};\theta\right).
\]
}
The updated experts are used in subsequent deployment rounds, allowing rollout experience to progressively improve the corresponding manipulation skills. Section~\ref{sec:supp_rollout_adaptation} provides the candidate-construction details, review criteria, and rollout statistics.

%% file: section/05_experiments.tex
\section{Experiments}
\label{sec:experiments}

\providecolor{tablegray}{gray}{0.95}
Our experiments are based on EMERGE-Policy: \url{https://emerge-policy.github.io/EMERGE-Policy/}. Our experiments are designed to investigate five questions:
\textbf{RQ1:} Whether skill-oriented data organization enables a harness-based RUA system to maintain strong performance on standard manipulation tasks?
\textbf{RQ2:} Whether trajectories collected during agent execution can lead to continuous improvement of the RUA system? 
\textbf{RQ3:} Sensitivity analysis: For the same task distribution benchmark, what impact do different numbers of skill-based harnesses have on the system performance?
\textbf{RQ4:} How effective is \method in real-world deployment, and can tighter coupling between the harness and the agent improve success rates and robustness relative to baseline methods?
\textbf{RQ5:} How does \method compare with existing RUA frameworks in skill-level execution efficiency?

\subsection{Experimental Setup}
\label{sec:experimental_setup}

\paragraph{System Construction and Training.}
We reorganize the original demonstrations into skill-specific datasets with local instructions and train a LoRA adapter for each skill expert using a shared VLA backbone. We use \texttt{GPT-6.1 Sol} as high-level agent to handle task planning and skill selection, while the selected expert performs local manipulation through its skill harness.

During deployment, a driver-level collector records observations, executed actions, and execution metadata from VLA policies, VLM-generated actions, and other control operations. Candidate trajectory segments are organized by skill type and undergo basic eligibility checks. A low-frequency VLM reviewer examines sampled frames, local instructions, and execution records to assess completion, execution quality, and semantic consistency.

Accepted segments are combined with the corresponding demonstration datasets to fine-tune the skill-specific LoRA adapters while keeping the shared backbone fixed. This augmentation incorporates observations and states from agent execution into skill training.

\paragraph{Training Configuration.}
For clarity, we refer to the shared VLA backbone $\theta$ in
Section~\ref{sec:data} as the \emph{Stage-I model}. The subsequent training
of the skill-specific LoRA parameters $\phi_k^{(0)}$ with $\theta$
frozen is referred to as \emph{Stage II}.

The Stage-I model is obtained by jointly fine-tuning a shared dense VLA
on the union of all skill-oriented demonstration datasets. Stage I
comprises 20,000 optimization steps for LIBERO and 10,000 steps for
both RoboDojo and the eight-stage real-world task. In Stage II, an independent 
LoRA adapter is trained for each skill in the attention and feed-forward
layers of the action expert. We use rank-32 LoRA adapters with
$\alpha=32$, and all parameters of $\theta$ remain frozen during this
stage. Both stages use AdamW.

Each LIBERO skill adapter is trained for 5,000 steps. For the RoboDojo 
expert bank, the per-adapter training budgets are 10,000 steps
for \textsc{Pick}, 5,000 steps each for \textsc{Insert} and
\textsc{Stack}, and 2,000 steps for each remaining skill.

For the real-world experiment, the task-level $\pi_{0.5}$ baseline and
the shared Stage-I dense VLA are each fine-tuned for 10,000 steps from
the same pretrained checkpoint, as described above. Starting from the resulting Stage-I
checkpoint, the Stage-II \textsc{Open}, \textsc{Pick}, \textsc{Place},
and \textsc{Close} adapters receive 1,500, 2,000, 2,000, and 1,000
additional skill-specific optimization steps, respectively.
The 10,000-step budget covers only the dense fine-tuning stage.

We use action-chunk horizons of $h=10$ for LIBERO, $h=32$ for RoboDojo, and
$h=50$ for the real-world experiments. Within each experimental
setting, the action-chunk horizon $h$ remains unchanged between the Stage-I model
and the Stage-II skill experts.

\paragraph{Evaluation Protocol.}
We use success rate (SR) as the primary evaluation metric. On LIBERO, we report an average result over three runs. On LIBERO-Plus, we compare performance before and after augmentation under five-expert and seven-expert configurations. On RoboDojo, we report Score and SR across capability dimensions. 

\paragraph{Simulation Evaluation Protocol.}
We evaluate policies on LIBERO, LIBERO-Plus, and RoboDojo using
success rate as the primary metric, and additionally report the
benchmark score on RoboDojo. On LIBERO, we conduct three runs of 10
rollouts per task. Success rates are first averaged across tasks 
within each suite and then equally averaged across the four suites to 
obtain the overall score. On LIBERO-Plus, we conduct at least 100 rollouts 
for each evaluation dimension, report the corresponding dimension-level 
success rates, and compute Overall as their unweighted average. 
On RoboDojo, we conduct five episodes per task and report the average 
success rate and benchmark score for each dimension. 

For our agent-based evaluations, we extend the benchmark-defined episode
step limits to provide sufficient execution budget for multi-stage skill
execution. This modification affects only the maximum number of
environment steps; the original task definitions, success criteria, and
scoring functions remain unchanged.

\subsection{Results on Benchmarks}

\begin{table*}[t]
\centering
\caption{
LIBERO task performance and LIBERO-Plus perturbation robustness.
Original denotes the average success rate across four LIBERO task suites, while seven perturbation columns and Overall report performance on LIBERO-Plus.
Values are success rates (\%).
\textbf{Bold} and \underline{underlined} indicate the best and second-best results among the methods, respectively.
Dashes indicate unavailable results.
}
\label{tab:libero_combined}

\setlength{\tabcolsep}{5pt}
\renewcommand{\arraystretch}{1.1}

\resizebox{\textwidth}{!}{%
\begin{tabular}{lc|cccccccc}
\toprule
\textbf{Method}
& \textbf{Original}
& \textbf{Robot State}
& \textbf{Language}
& \textbf{Layout}
& \textbf{Background}
& \textbf{Sensor}
& \textbf{Camera}
& \textbf{Light}
& \textbf{Overall} \\
\midrule

OpenVLA~\cite{kim2024openvla}
& 76.5 & 3.5 & 23.0 & 28.5 & 34.8
& 15.2 & 0.8 & 8.1 & 15.6 \\

$\pi_0$~\cite{black2024pi0}
& 94.2 & 61.0 & 63.5 & 76.4 & 79.0
& 80.1 & 61.0 & 85.0 & 53.6 \\

OpenVLA-OFT~\cite{kim2025fine}
& 97.1 & 21.7 & 81.0 & 68.7 & 91.0
& 78.6 & 55.6 & 92.7 & 67.9 \\

\rowcolor{tablegray}
$\pi_{0.5}$~\cite{intelligence2025pi_}
& 96.8 & 75.4 & 85.6 & 85.7 & 94.6
& 89.7 & 75.4 & 96.9 & 85.7 \\

Fast-WAM~\cite{yuan2026fast}
& 97.6 & 44.5 & 68.9 & 60.7 & 53.7
& 37.7 & 16.4 & 78.2 & 51.5 \\

Cosmos-Policy~\cite{kim2026cosmos}
& 98.5 & 63.3 & 81.7 & 82.2 & 88.9
& \textbf{92.7} & 75.8 & 96.5 & 82.2 \\

StarVLA-$\alpha$~\cite{ye2026starvla}
& 97.8 & 64.3 & 86.2 & 79.1 & \textbf{98.1}
& 80.2 & 52.5 &\textbf{97.8} & 79.7 \\

AtomicVLA~\cite{zhang2026atomicvla}
& 97.8 & -- & -- & -- & --
& -- & -- & -- & -- \\

HarnessVLA~\cite{zhang2026harness}
& 96.0 & -- & -- & -- & --
& -- & -- & -- & -- \\

RoboHarness~\cite{huang2026roboharness}
& \underline{98.7}
& \underline{90.4}
& \textbf{97.0}
& 86.8
& \underline{97.1}
& 90.3
& \textbf{87.6}
& \underline{97.4}
& \underline{91.9} \\

EMERGE-Policy~\cite{fang2026emerge}
& \textbf{98.8}
& 87.6
& 87.5
& \underline{91.6}
& 89.7
& 84.2
& 84.9
& 92.4
& 88.3 \\

\midrule
\textsc{\method (w/o Adapt.)}
& 97.0
& \textbf{92.5} 
& \underline{96.0} 
& 85.9 
& 92.9 
& 87.7
& 73.6
& 96.3 
& 89.3 \\

\textsc{\method (w/ Adapt.)}
& --
& 90.0
& 94.2
& \textbf{93.8}  
& 96.6 
& \underline{90.9}
& \underline{86.6}
& 95.6 
& \textbf{92.5} \\

\bottomrule
\end{tabular}%
}
\end{table*}

\paragraph{Standard LIBERO and LIBERO-Plus~\cite{fei2026liberoplus} robustness under seven perturbation types.}

LIBERO contains 40 manipulation tasks and 2,000 demonstration trajectories. At each step, the policy receives external and wrist-mounted images plus a 7-dimensional robot state vector. It outputs 7-dimensional Cartesian actions.

We organize the demonstrations into seven skill categories:
\textit{Pick}, \textit{Place}, \textit{Push}, \textit{Insert}, \textit{Open}, \textit{Close}, and \textit{Turn}.
For each skill category, we train an independent LoRA adapter to specialize the policy as a harness in the corresponding manipulation behavior. During inference, the high-level Agent determines the current skill label and routes the input to the corresponding skill expert, i.e., the LoRA adapter associated with that skill.

Table~\ref{tab:libero_combined} summarizes the LIBERO and LIBERO-Plus results. On the original LIBERO benchmark, \method without adaptation (represented by w/o ADAPT.) achieves a success rate of 97.0\%, demonstrating competitive in-distribution performance, although it remains below EMERGE-Policy (98.8\%) and RoboHarness (98.7\%). Under the LIBERO-Plus perturbation benchmark, adaptation substantially improves robustness (represented by w/ ADAPT.), increasing the overall success rate from 89.3\% to 92.5\%, the best result among all compared methods. The adapted model performs particularly well under layout and background shifts, achieving 93.8\% and 96.6\%, respectively. It also improves robustness to camera viewpoints and sensor noise by 13.0 and 3.2 percentage points. These results demonstrate the effectiveness of skill adaptation for handling distribution shifts.

\paragraph{Results on RoboDojo}
We test \method on RoboDojo's complex bimanual tasks. The training set has 35 tasks and 3,500 demonstrations. The policy takes one external view, two wrist views, and the 14-dimensional robot state, and outputs 14-dimensional bimanual actions.

Each skill segment is additionally annotated with an active-arm label from
$\{\textit{Left}, \textit{Right}, \textit{Both}\}$.
During training, the model always receives the complete robot state and all visual observations, regardless of the active arm. However, the action loss is computed only over the action channels associated with the annotated active arm. Therefore, for a \textit{Left} or \textit{Right} segment, the action channels of the inactive arm do not contribute to optimization, while both arms contribute to the loss for a \textit{Both} segment.
Table~\ref{tab:robodojo_results} presents the experimental results of some representative models and RUA systems on the RoboDojo leaderboard.

\begin{table*}[t]
    \centering
    \caption{
        Results on RoboDojo across five capability dimensions.
        Each entry reports score/success rate (\%).
    }
    \label{tab:robodojo_results}

    \normalsize
    \setlength{\tabcolsep}{5pt}
    \renewcommand{\arraystretch}{1.1}

    \begin{adjustbox}{max width=\textwidth}
    \begin{tabular}{lcccccc}
        \toprule
        \textbf{Method}
        & \textbf{Generalization}
        & \textbf{Memory}
        & \textbf{Precision}
        & \textbf{Long-Horizon}
        & \textbf{Open}
        & \textbf{Average} \\
        \midrule

        VLAct~\cite{yang2026beyond}
        & 9.54 / 6.50
        & 0.66 / 0.56
        & 20.62 / 15.25
        & 20.12 / 13.67
        & 2.37 / 2.25
        & 10.66 / 7.60 \\

        InternVLA-A1.5~\cite{internvla_a15}
        & 10.36 / 7.00
        & 4.93 / 3.56
        & 15.23 / 10.17
        & 23.80 / 13.75
        & 1.43 / 1.42
        & 11.15 / 7.14 \\

        \rowcolor{tablegray}
        $\pi_{0.5}$~\cite{intelligence2025pi_}
        & 13.38 / 8.00
        & 5.78 / 4.56
        & 12.40 / 5.50
        & 23.54 / 14.67
        & 1.98 / 1.67
        & 11.41 / 6.91 \\

        Spatial Forcing~\cite{li2026spatialforcing}
        & 14.12 / 9.50
        & 5.43 / 4.11
        & 17.33 / 10.58
        & 23.26 / 14.58
        & 1.78 / 1.58
        & 12.38 / 8.04 \\

        Hy-Embodied-0.5-VLA~\cite{zhang2026hy}
        & 11.78 / 8.50
        & 13.37 / 12.11
        & 13.81 / 8.00
        & 25.74 / 14.92
        & 0.65 / 0.58
        & 13.07 / 8.80 \\

        EMERGE-Policy~\cite{fang2026emerge}
        & 15.37 / 9.17
        & 25.00 / 22.51
        & 12.40 / 7.38
        & 29.54 / 17.42
        & 19.98 / 11.20
        & 20.46 / 13.54 \\

        \midrule
        \textsc{\method}
        & \textbf{27.71 / 25.00}
        & \textbf{29.71 / 28.57}
        & \textbf{40.13 / 37.50}
        & \textbf{30.00 / 20.83}
        & \textbf{34.17 / 33.33}
        & \textbf{32.03 / 28.68} \\

        \bottomrule
    \end{tabular}
    \end{adjustbox}
\end{table*}

Among the reported dimensions, Precision achieves the highest success rate at 37.50\%, followed by Open, Memory, and Generalization with success rates of 33.33\%, 28.57\%, and 25.00\%, respectively. The success rate on Long-horizon is 20.83\%. These results evaluate generalization, memory, precision, and long-horizon execution beyond LIBERO.

Successful agent trajectories can improve skill-level VLA policies. They introduce states beyond demonstrations, particularly under sensor noise and object layout shifts. Segmentation retains skill structure while removing reasoning pauses and irrelevant frames.

\subsection{Ablation Study}

\subsubsection{Rollout Data Augmentation}

\begin{wrapfigure}{r}{0.50\columnwidth}
  \vspace{-0.5\baselineskip}
  \centering
  \includegraphics[width=\linewidth]{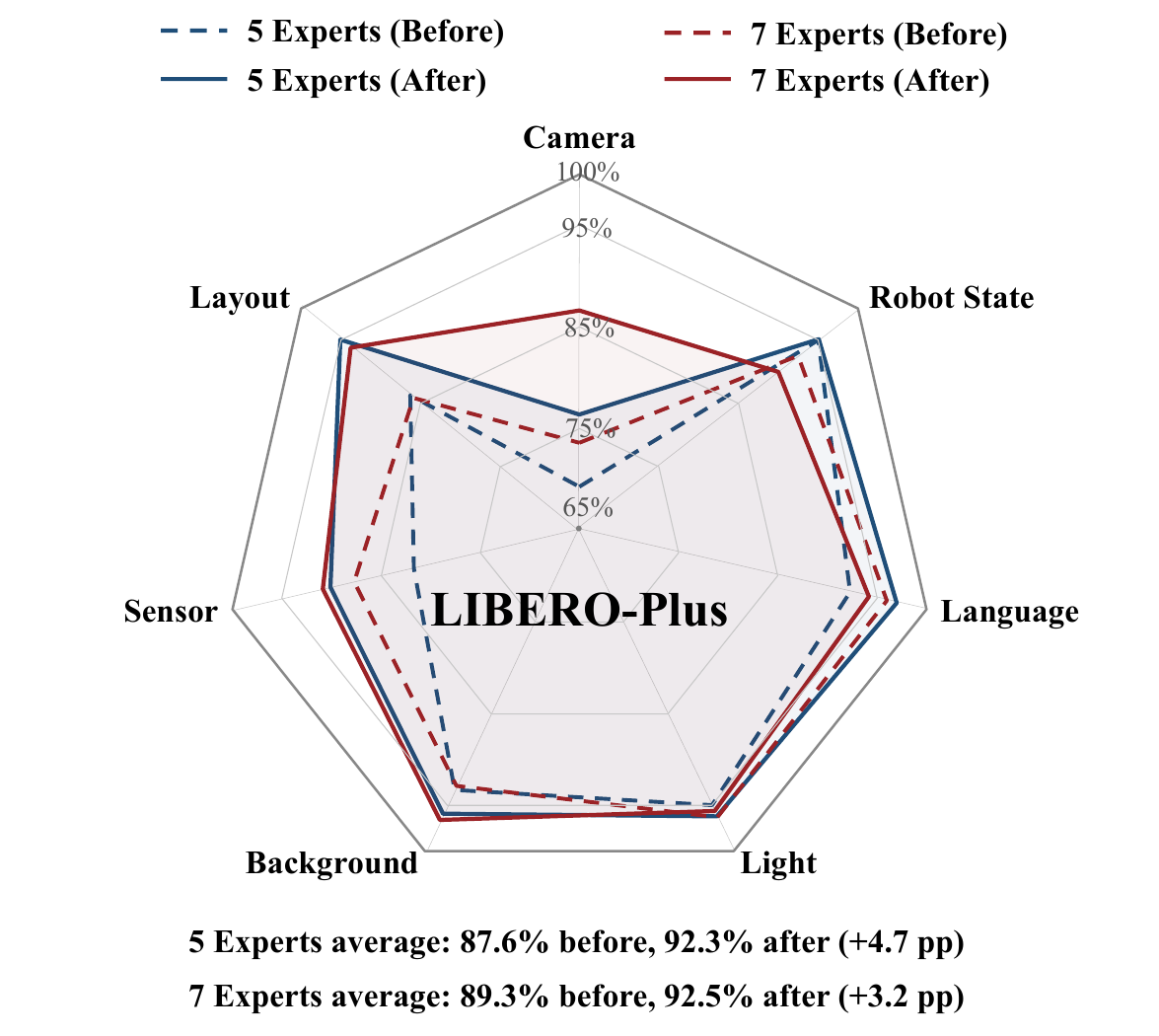}
  \caption{LIBERO-Plus success rates before and after rollout data augmentation for the five-expert and seven-expert configurations.}
  \label{fig:data_augmentation}
  \vspace{-0.5\baselineskip}
\end{wrapfigure}

To answer \textbf{RQ2} and \textbf{RQ3}, we evaluate the effect of execution time improvement under distribution shifts and the effect of skill numbers; we compare the performance before and after augmentation across several LIBERO-Plus dimensions. The results are shown in Fig.~\ref{fig:data_augmentation}.

The effect of execution time data augmentation varies across shift dimensions and expert configurations. The five-expert configuration improves performance across all seven dimensions, although the gains on Robot Initial States and Light Conditions are relatively small, at 0.1 and 1.2 percentage points, respectively. In contrast, the seven-expert configuration achieves substantial improvements on Camera Viewpoints and Objects Layout, but decreases on Robot Initial States, Language Instructions, and Light Conditions by 2.5, 1.8, and 0.7 percentage points, respectively. Overall, execution time data augmentation improves the average out-of-distribution success rate in both configurations, while its dimension-level effect depends on the type of distribution shift and the expert configuration.

Across the two configurations, the largest gains are concentrated in Camera Viewpoints, Objects Layout, and Sensor Noise, suggesting that runtime data augmentation continuous improves robustness to visual and spatial variations.

\subsubsection{Skill Specialization Ablation}
\label{sec:supp_expertization}

To assess the effect of skill specialization, we compare a shared dense
VLA with skill-specific LoRA experts initialized from the same dense
checkpoint. The shared variant uses a single parameter set across all
skills, whereas the specialized variant assigns an independent LoRA
adapter to each skill. Neither variant uses rollout-collected data, so
the comparison measures the effect of the complete skill-specialization
stage before rollout-based adaptation.

\begin{table}[!t]
    \centering
    \caption{
    Effect of skill specialization on LIBERO-Plus perturbation robustness.
    \method{} (Shared Dense) uses a single shared VLA across all skills,
    whereas \method{} (Skill LoRA) assigns an independent LoRA adapter to
    each skill. The latter corresponds to \method{} (w/o Adapt.) above. Neither configuration uses rollout-collected data. 
    Values are success rates (\%); $\Delta$ denotes the change from the 
    shared policy to the skill experts in percentage points.
    }
    \label{tab:supp_expertization}

    \normalsize
    \setlength{\tabcolsep}{4pt}
    \renewcommand{\arraystretch}{1.12}
    \begin{adjustbox}{max width=\linewidth}
    \begin{tabular}{@{}lcccccccc@{}}
        \toprule
        \textbf{Method}
        & \textbf{Robot State}
        & \textbf{Language}
        & \textbf{Layout}
        & \textbf{Background}
        & \textbf{Sensor}
        & \textbf{Camera}
        & \textbf{Light}
        & \textbf{Overall} \\
        \midrule

        Shared Dense
        & \textbf{93.3} & 87.6 & 81.9 & 91.4 
        & 81.9 & 67.6 & 95.2 & 85.6 \\

        Skill LoRA
        & 92.5 & \textbf{96.0} & \textbf{85.9} & \textbf{92.9}
        & \textbf{87.7} & \textbf{73.6} & \textbf{96.3} & \textbf{89.3} \\
        
        \addlinespace
        $\Delta$
        & $-0.8$ & $+8.4$ & $+4.0$ & $+1.5$
        & $+5.8$ & $+6.0$ & $+1.1$ & $+3.7$ \\
        
        \bottomrule
    \end{tabular}
    \end{adjustbox}
\end{table}

As shown in Table~\ref{tab:supp_expertization}, replacing the shared
dense policy with skill-specific LoRA experts increases the overall
LIBERO-Plus success rate from 85.6\% to 89.3\%, a gain of
3.7 percentage points. Performance improves on six of the seven
distribution shifts. The largest gains occur under Language, Camera,
and Sensor perturbations, with improvements of 8.4, 6.0, and
5.8 percentage points, respectively. Layout also improves by
4.0 percentage points, while Background and Light exhibit smaller
gains.

Robot State is the only dimension that decreases, with a drop of
0.8 percentage points. These results indicate that assigning an
independent LoRA expert to each skill improves overall perturbation
robustness relative to a shared dense policy, with gains that vary by shift.

\subsection{Real-World Experiments}


\begin{figure}[tbp]
    \centering
    \includegraphics[width=\linewidth]{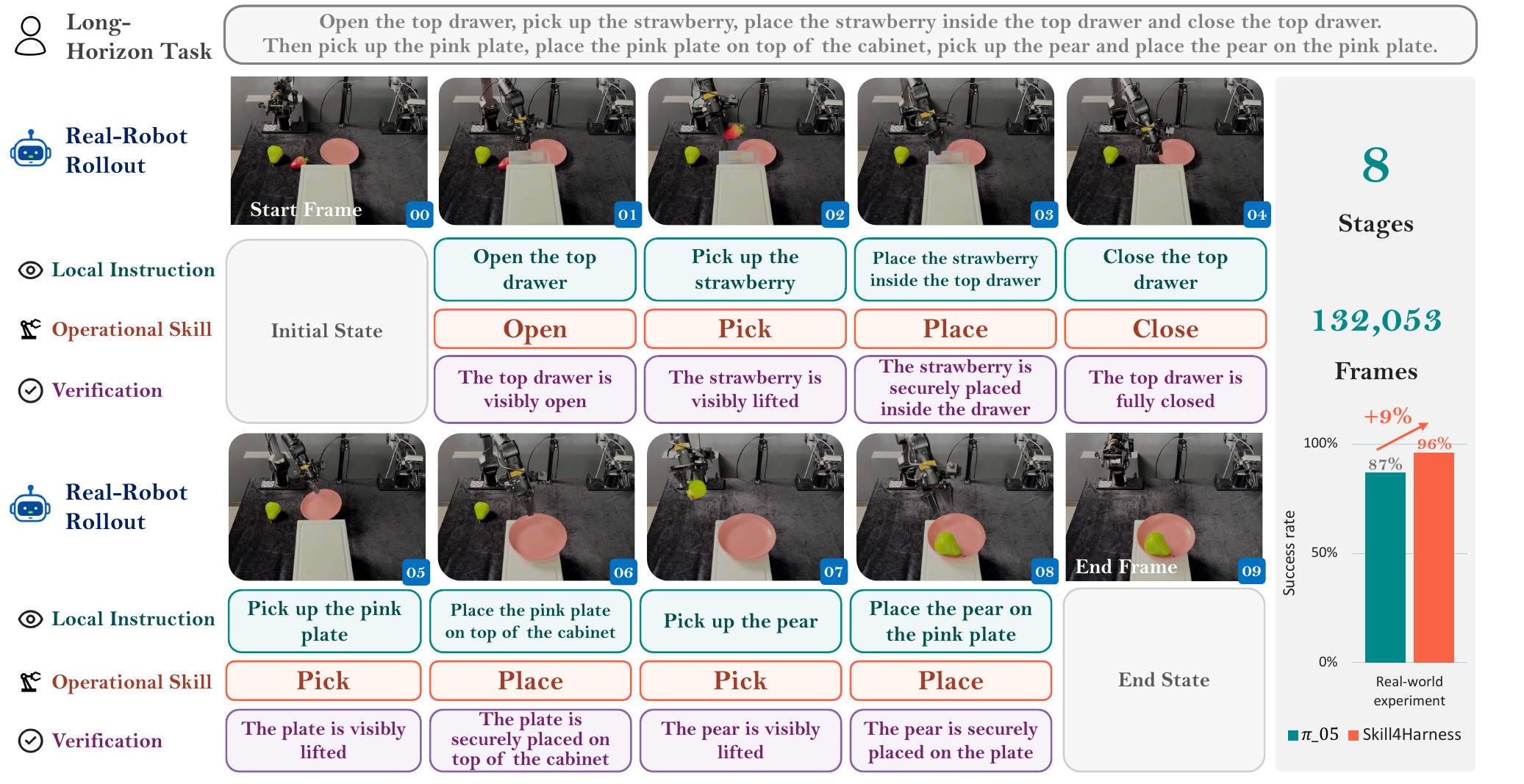}
    \caption{
    Real-world long-horizon evaluation. A representative rollout is
    aligned with the local instruction, operational skill, and
    verification criterion of each stage. The right panel summarizes
    the training-set scale and end-to-end task success over 100 trials
    per method. The rollout frames were captured using a separate
    external camera solely for visualization and were not provided to
    either policy.
    }
    \label{fig:real_world_experiment}
\end{figure}

\subsubsection{Eight-Stage Long-Horizon Task}

To answer \textbf{RQ4}, we evaluate \method in a real-world
long-horizon manipulation setting using a Piper single-arm robot.
Specifically, we investigate whether its skill-oriented agent--harness
design can reliably coordinate reusable manipulation skills across an
eight-stage task and improve end-to-end task success over a task-level
$\pi_{0.5}$ baseline under the same deployment conditions.

The training set contains 100 long-horizon demonstrations totaling 132,053 frames. Each trajectory has eight manipulation stages, yielding 800 segments from four reusable skills: \textsc{Open}, \textsc{Pick}, \textsc{Place}, and \textsc{Close}. The policy receives external and wrist-camera images with the 7-DoF robot state, and predicts 7-DoF absolute joint-position actions over a horizon of 50.

The task comprises three subtasks with eight stages: \textit{1) Store the strawberry:} open the top drawer, pick up the
    strawberry, place it inside the drawer, and close the drawer.
    \textit{2) Place the plate:} pick up the pink plate and place it
    on top of the cabinet.
    \textit{3) Place the fruit:} pick up the pear and place it on the
    pink plate.

Both \method and the $\pi_{0.5}$ baseline are initialized from the same
pretrained \texttt{pi05\_base}
checkpoint and undergo 10,000 steps of dense fine-tuning. The skill-specific LoRA experts then receive additional training.
The baseline is trained directly on 100 original real-world demonstration trajectories using task-level language instructions, whereas \method segments the same demonstrations according to its action stages into four local skill categories: \textit{Open}, \textit{Pick}, \textit{Place}, and \textit{Close}. The resulting skill segments are jointly trained with segment-level language instructions and used for skill-expert adaptation.
The observation and action interfaces, action horizon, deployment
conditions, and evaluation protocol are kept consistent.

For evaluation, each policy is evaluated
over 100 trials. A trial is considered successful only if all required
manipulation stages succeed in order without intervention.
We reset the environment by hand between trials.

Fig.~\ref{fig:real_world_experiment} shows a stage-wise real-robot rollout.
Over 100 real-world trials, \method{} achieves 96\% end-to-end success versus 87\% for the $\pi_{0.5}$ baseline (Fig.~\ref{fig:real_world_experiment}). The 9-percentage-point gain supports reliable skill coordination.

\subsubsection{Sequential Tube Insertion}
\label{sec:supp_real_tube}

\begin{figure}[tbp]
    \centering
    \includegraphics[width=0.7\linewidth,trim=5.8cm 0 5.8cm 0,clip]{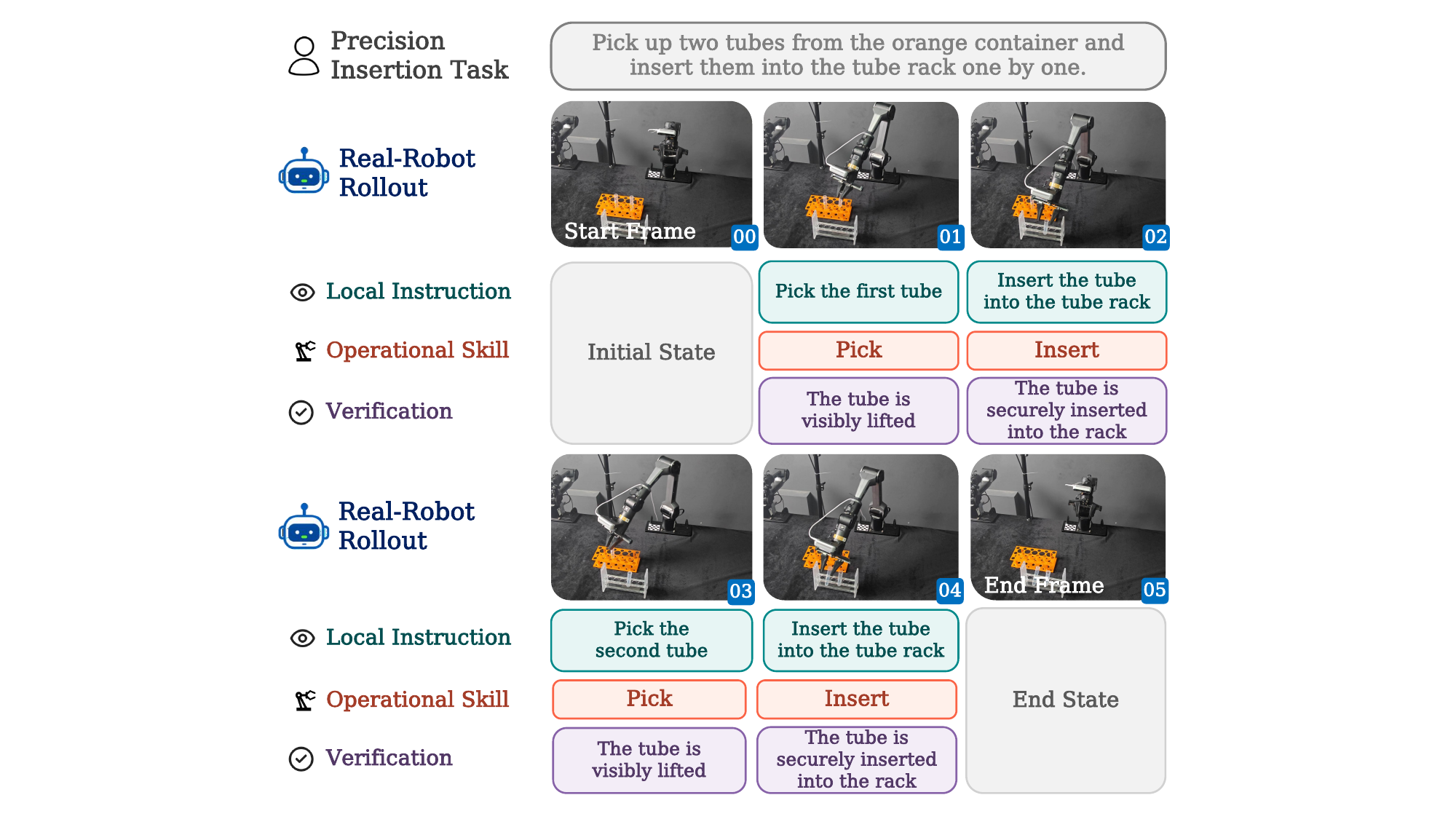}
    \caption{
    \textbf{Sequential tube insertion.} Two \textsc{Pick}--\textsc{Insert}
    sequences show stage instructions, skills, and completion checks.
    }
    \label{fig:tube_insertion}
\end{figure}

The four-stage task tests skill reuse by repeating
\textsc{Pick}--\textsc{Insert} for two tubes (Fig.~\ref{fig:tube_insertion}).

The training set contains 50 demonstrations, each segmented into two
\textsc{Pick} and two \textsc{Insert} stages, yielding 100 segments per
skill. Both methods use the same pretrained \texttt{pi05\_base}
checkpoint. The $\pi_{0.5}$ baseline is trained on complete trajectories
for 5,000 steps, whereas \method{} uses skill-level data for 5,000 steps
followed by 2,000 additional LoRA steps for each expert.
Over 50 real-world trials, success requires picking and inserting both
tubes in the prescribed order without human intervention. \method{}
achieves 82\% (41/50), compared with 76\% (38/50) for the baseline, an
absolute gain of 6\%.

\subsubsection{Robustness of the Eight-Stage Task}
\label{sec:supp_real_robustness}

We evaluate \method{} on the eight-stage task under three controlled
deployment perturbations. Lighting variation changes the ambient
illumination, while object-layout variation changes the initial object
positions without altering the task goal. Execution interruption
temporarily halts an active skill, after which the system resumes from
the current state without resetting the scene. We use the original
checkpoint without further training or adaptation. Success requires
completing all eight stages in order without human intervention.

\begin{table}[!htb]
    \centering
    \caption{End-to-end success on the real-world eight-stage task. The
    unperturbed result is from the 100-trial evaluation above; each perturbation is evaluated over 50 trials.}
    \label{tab:real_world_robustness}

    \small
    \setlength{\tabcolsep}{8pt}
    \begin{tabular}{@{}lcc@{}}
        \toprule
        \textbf{Condition}
        & \textbf{Trials}
        & \textbf{Success Rate (\%)} \\
        \midrule
        Unperturbed           & 100 & 96 \\
        Lighting Variation    & 50  & 94   \\
        Object-Layout Variation & 50  & 90   \\
        Execution Interruption  & 50  & 90   \\
        \bottomrule
    \end{tabular}
\end{table}

As shown in Table~\ref{tab:real_world_robustness}, end-to-end success
remains at or above 90\% under all three perturbations. Lighting
variation has the smallest effect, reducing success from 96\% to 94\%.
Object-layout variation and execution interruption are more challenging,
but \method{} still achieves 90\% in both settings, corresponding to a
6-percentage-point decrease. Since all results are obtained using the
same fixed checkpoint, they indicate that the skill experts and
agent--harness execution pipeline retain substantial robustness to
visual and spatial changes and can resume long-horizon execution after
temporary interruptions.

\subsection{Skill-Level Execution Efficiency}

\begin{table}[t]
    \centering
    \caption{
    Skill-level API usage and response overhead. Each row reports results
    averaged over 20 executions covering multiple selected skill segments.
    Tokens include both input and output tokens. API time denotes the
    cumulative agent-side waiting time for complete API responses. Lower is
    better ($\downarrow$).
    }
    \label{tab:skill_efficiency}

    \small
    \begin{tabular}{@{}lrrr@{}}
        \toprule
        \textbf{Method}
        & \textbf{Tokens (M)$\downarrow$}
        & \textbf{Calls $\downarrow$}
        & \textbf{API Time (min) $\downarrow$} \\
        \midrule
        GPT-6 Astra & 0.09 & 12.4 & 2.13 \\
        \method       & \textbf{0.07} & \textbf{4.6} & \textbf{0.57} \\
        \bottomrule
    \end{tabular}
\end{table}

For \textbf{RQ5}, we compare \method{} and GPT-6 Astra~\cite{zhang2026unexpected} on matched RoboDojo subtasks, measuring tokens, completed calls, and cumulative API response time.

Table~\ref{tab:skill_efficiency} shows that \method{} reduces API calls from 12.4 to 4.6 (62.9\%) and cumulative API response time from 2.13 to 0.57 minutes (73.2\%) relative to GPT-6 Astra.

In \method{}, the agent selects and coordinates skills while the VLA expert executes actions. GPT-6 Astra stays in the execution loop, requiring more API interactions and greater cumulative waiting time.

\section{Rollout-Based Improvment}
\label{sec:supp_rollout_adaptation}
In Section \ref{sec:Improvment}, we propose using the policy execution process to implement the idea of augmenting the RUA system through recursive self-improvment, and in this section we will detail the specific experimental procedures and present the results.

\subsection{Rollout recording and segmentation}

\paragraph{Rollout recording.}
We collect skill-level training data from rollouts generated during
ordinary task execution. At each control step, a collector at the robot
driver records the images $\mathcal{I}_t$, robot state $s_t$, executed
action $a_t$, local instruction $\ell_t$, and metadata $\eta_t$
identifying the action source and invocation, forming the rollout $\rho$
of Section~\ref{sec:Improvment}. Recording at the driver captures actions
from VLA policies, VLM-generated actions, and other control operations
in one time sequence. When a policy predicts an action chunk, each
action executed by the driver is aligned to the observation at its
control step. Candidate review runs outside the control loop.

\paragraph{Candidate boundaries and skill assignment.}
From the local instructions and execution records, we identify candidate
intervals in each rollout, each with an inclusive interval $[l_i,r_i]$,
a local instruction $\ell_i$, and a skill label $k_i$. The interval
follows the scope of the operation, so a change in invocation or action
source does not by itself determine a boundary. For example, an
invocation that positions the gripper over an object and a later one
that closes the gripper and lifts it form one \textsc{Pick} candidate
when they serve the same grasp of the same object, whereas transporting
the object to a requested destination and releasing it is a distinct
placement objective. Candidates keep their observation--action alignment
and action-source metadata, and are pooled by skill across the rollouts
of the current round into $\mathcal{C}_k^{(n)}$
(Section~\ref{sec:Improvment}).

\begin{figure}[tbp]
    \centering
    \includegraphics[width=\linewidth]{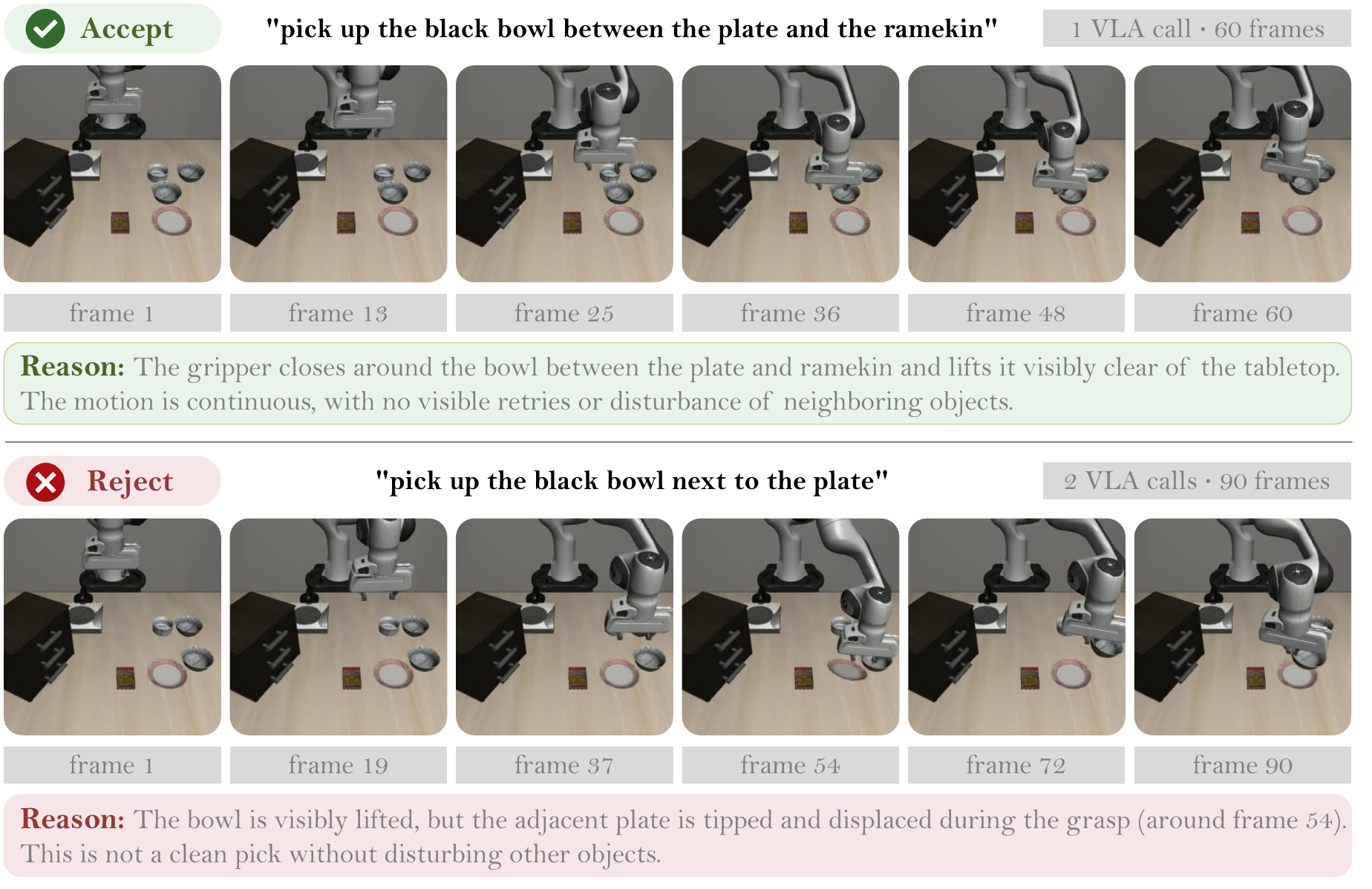}
    \caption{VLM review of rollout-collected skill candidates. The
    reviewer assesses each candidate using its local instruction,
    execution metadata, and sampled frames. The upper example is accepted
    as a clean pick, whereas the lower example is rejected for disturbing
    nearby objects, illustrating that acceptance considers both skill
    completion and execution quality.}
    \label{fig:supp_rollout_review}
\end{figure}

\paragraph{Eligibility checks and reviewer input.}
Before VLM review, we remove candidates that contain more than 100
executed control steps, conflict with the assigned skill, span multiple
skills without a clear target, or show severe occlusion across camera
views. GPT-6.1 Sol then reviews each remaining candidate using its skill
label, local instruction, execution metadata, and sampled initial,
intermediate, and final frames. The instruction specifies the object,
target, and operation to be checked. The initial and final frames show
the state change, while the intermediate frames show how it was
achieved. In Fig.~\ref{fig:supp_rollout_review}, both \textsc{Pick}
candidates reach the intended final state, but the lower one is rejected
because it disturbs a neighboring object. The reviewer therefore
assesses both skill completion and the quality of the actions that
would enter the training data.

\subsection{Acceptance criteria.}
Consistent with Fig.~\ref{fig:supp_rollout_review}, the reviewer accepts
a candidate only when the requested state change is visible and the
intermediate actions form a coherent execution of the assigned skill.
The following examples specify these criteria for the LIBERO skills
described in Appendix~\ref{sec:supp_skill_construction}.

\begin{enumerate}[leftmargin=*]
\item \textsc{Pick}. The object must visibly lift and move with the
closed gripper without displacing nearby objects; closing the gripper
while the object stays on the surface is insufficient. Brief alignment
before a successful grasp is accepted, whereas repeated failed attempts
or disturbance of other objects cause rejection, even if the final frame
shows the object in hand.

\item \textsc{Place}. The reviewer follows the held object through
transport and release. The object must be released and come to rest at
the target named in the local instruction; holding it above the target
does not establish completion.

\item \textsc{Turn}. The control must visibly rotate toward and reach
the requested configuration. Contact without visible rotation is
insufficient, and the final configuration must be identifiable from the
available views.
\end{enumerate}

Across skills, the reviewer rejects incomplete operations, clearly
inefficient execution, disturbance of unrelated objects, unrelated
manipulation, segments containing an additional independent skill, and
candidates with insufficient visual evidence. This decision is
$R_{\mathrm{VLM}}(c,k)$ in Section~\ref{sec:Improvment}, and the accepted
candidates form $\mathcal{A}_k^{(n)}$. Each candidate interval must provide
suitable supervision for its assigned expert, even when the overall
rollout succeeds.

\subsection{Training sample construction and expert updates.}
Accepted intervals are converted into training samples with their local
instructions, using the chunk-boundary rules and action-channel masks of
Section~\ref{sec:data}, so they share the representation of the
demonstration samples. In round $n$, the samples from
$\mathcal{A}_k^{(n)}$ are added to $\mathcal{D}_k^{(n)}$, keeping the
demonstrations and all earlier accepted samples, to form
$\mathcal{D}_k^{(n+1)}$. We then continue fine-tuning the adapter from
$\phi_k^{(n)}$ with the shared backbone $\theta$ fixed. Thus, a reviewed
\textsc{Pick} interval supervises the \textsc{Pick} expert even when its
rollout also contains placement or opening operations. The updated
adapters are available to the agent in subsequent deployment rounds.

\subsection{Recursive Rollout-Based Improvement}
\label{sec:supp_multiround_adaptation}

To examine whether rollout-based adaptation provides recursive improvment over
successive update cycles, we conduct a second adaptation round for the
seven-expert LIBERO configuration. All variants are evaluated on
LIBERO-Plus following the same evaluation protocol.

\begin{table}[!t]
    \centering
    \caption{
    Effect of successive rollout-based adaptation rounds on LIBERO-Plus.
    w/o Adapt.\ denotes the skill experts before incorporating rollout data ($\phi_k^{(0)}$),
    while Rounds 1 and 2 denote successive adaptation cycles ($\phi_k^{(1)}$ and $\phi_k^{(2)}$). Values are
    success rates (\%).
    }
    \label{tab:supp_multiround_adaptation}

    \small
    \setlength{\tabcolsep}{4pt}
    \renewcommand{\arraystretch}{1.12}
    \begin{adjustbox}{width=\linewidth}
    \begin{tabular}{@{}lcccccccc@{}}
        \toprule
        \textbf{Method}
        & \textbf{Robot State}
        & \textbf{Language}
        & \textbf{Layout}
        & \textbf{Background}
        & \textbf{Sensor}
        & \textbf{Camera}
        & \textbf{Light}
        & \textbf{Overall} \\
        \midrule

        w/o Adapt.
        & 92.5 & \textbf{96.0} & 85.9 & 92.9
        & 87.7 & 73.6 & 96.3 & 89.3 \\
        
        Round 1
        & 90.0 & 94.2 & \textbf{93.8} & \textbf{96.6}
        & 90.9 & \textbf{86.6} & 95.6 & 92.5 \\
        
        Round 2
        & \textbf{94.5} & 94.5 & 93.5 & 96.4
        & \textbf{94.5} & 83.6 & \textbf{97.3}
        & \textbf{93.5} \\

        \bottomrule
    \end{tabular}
    \end{adjustbox}
\end{table}

As shown in Table~\ref{tab:supp_multiround_adaptation}, the overall
LIBERO-Plus success rate increases from 89.3\% without adaptation to
92.5\% after Round 1 and 93.5\% after Round 2. The second round therefore
provides an additional gain of 1.0 percentage point, resulting in a
cumulative improvement of 4.2 percentage points over the unadapted
experts.

Relative to Round 1, Round 2 improves Robot State, Sensor, and Light by
4.5, 3.6, and 1.7 percentage points, respectively. Language improves
slightly, while Layout and Background remain nearly unchanged. Camera
decreases by 3.0 percentage points, although it remains 10.0 points
above the unadapted result. Repeated rollout-based adaptation can further improve overall robustness,
though individual perturbations respond differently.

\paragraph{Rollout statistics.}
In each of the two adaptation rounds for the seven-expert LIBERO
configuration, we collected 700 rollouts and identified more than 3,000
candidate skill intervals. Of these, 1,800 intervals per round were
accepted for training. Table~\ref{tab:supp_skill_acceptance} pools both
rounds by skill.

\begin{table}[tbp]
    \centering
    \caption{Share of candidate intervals accepted for training by skill,
    pooled across both LIBERO adaptation rounds.}
    \label{tab:supp_skill_acceptance}
    \setlength{\tabcolsep}{6pt}
    \begin{tabular}{@{}lccccccc@{}}
        \toprule
        Skill & \textsc{Pick} & \textsc{Place} & \textsc{Push}
        & \textsc{Insert} & \textsc{Open} & \textsc{Close}
        & \textsc{Turn} \\
        \midrule
        Rate (\%) & 65.3 & 57.5 & 81.2 & 75.1 & 42.4 & 45.6 & 20.0 \\
        \bottomrule
    \end{tabular}
\end{table}

%% file: section/06_related_work.tex
\section{Related Work}
\label{sec:related_work}

\noindent\textbf{Skill-Level Data Construction.}
Temporal decomposition and skill abstraction support learning reusable behaviors from demonstrations. TACO~\cite{shiarlis2018taco} jointly learns trajectory alignment and sub-policies from task sketches specifying subtask order, without annotated temporal boundaries. LA4VLA~\cite{lin2026la4vla} combines robot-state cues, VLM-based segmentation, and human verification to construct atomic instruction--action pairs for vision-agnostic language--action pretraining. AtomicVLA~\cite{zhang2026atomicvla} combines trajectory-based atomic decomposition and semantic refinement with unified task planning, skill-guided action experts, and continual skill expansion. These studies connect structured demonstrations with reusable control and provide a basis for our skill-oriented data organization. We associate demonstration segments with temporal boundaries, concise manipulation instructions, and explicit skill identities. These annotations support training skill-specialized VLA policies using the same skill vocabulary exposed to the task-level agent.

\medskip
\noindent\textbf{Skill-Based Policy Orchestration.}
Language-model-based robot control spans skill selection, program synthesis, and direct action decisions. SayCan~\cite{ahn2022saycan} combines language-model scores with learned skill affordances, while Code as Policies~\cite{liang2023codeaspolicies} generates executable programs over perception and control APIs, including feedback-based control. A systematic study of hierarchical VLA agents~\cite{hu2026orchestrating} examines planners, controllers, termination conditions, observation representations, and memory within a shared control framework. Some works of postraining~\cite{huang2025co, intelligence2025pi} enhance the VLA’s capabilities, other systems allow foundation models to make finer-grained control decisions: Show-Harness~\cite{chen2026showharness} maps semantic action units to robot motions through embodiment-specific interpreters; Robo-Harness K1~\cite{li2026roboharnessk1} supplies spatial evidence through perception tools; and OpenRUA~\cite{chu2026openrua} gives coding agents terminal access to native ROS~2 interfaces. EMERGE-Policy~\cite{fang2026emerge} organizes heterogeneous capabilities as Operational, Imagination, and Evaluation Skills, with role-specific agents processing task-relevant evidence. Prior work~\cite{lu2026logiv, chen2026gap} organizes harnesses into graph structures. In our framework, an agent decomposes tasks and selects skill experts, and each skill-specialized VLA policy executes the selected step conditioned on a local instruction. Shared skill labels link each expert to its training data, and invocation records link rollout segments to the experts that executed them.

\medskip
\noindent\textbf{Deployment Data Augmentation and Policy Adaptation.}
Robot training data can be expanded through demonstration reuse and additional collection. MimicGen~\cite{mandlekar2023mimicgen} transforms object-centric subtask segments to generate demonstrations in new scenes. AutoRT~\cite{ahn2024autort} uses foundation models to coordinate teleoperated and autonomous data collection, and evaluates co-fine-tuning on the collected data. RoboCat~\cite{bousmalis2023robocat} deploys task-adapted policies to collect further trajectories, applies goal relabeling, and combines the resulting data with existing experience to train a new generalist. These works establish precedents for segment-based data reuse and experience-driven policy updates. Our pipeline records agent deployment trajectories, extracts candidate manipulation-skill segments from invocation records, and filters them before augmenting the corresponding skill datasets for fine-tuning. Within this setting, skill identities associate collected examples with the policies to be updated, linking data construction, runtime invocation, and subsequent adaptation.

%% file: section/07_conclusion.tex
\section{Conclusion}
\label{sec:conclusion}

We present \method, a Robot Use Agent framework that aligns demonstration annotation, expert training, agent invocation, and policy adaptation at the skill level. Task demonstrations are reorganized into temporally bounded skill segments with local instructions to train skill-specific LoRA experts on a shared VLA backbone. The agent invokes these experts through skill-specific harnesses, while reviewed rollout segments supply additional training data for targeted expert updates. This shared skill structure connects what the agent invokes with how each policy is trained and improved.

Experiments on LIBERO and LIBERO-Plus show competitive task performance and improved robustness through rollout-based adaptation. RoboDojo and real-robot evaluations further demonstrate skill composition for bimanual manipulation, long-horizon tasks, and sequential tube insertion, while skill-level comparisons show reduced API usage and response overhead. Our experts currently cover predefined skills. Expanding this repertoire through demonstrations and reviewed rollouts is a promising direction for broader task coverage.

%% file: section/08_experimental_details.tex

\FloatBarrier
